\pdfoutput=1
\documentclass[10pt,twocolumn]{article}
\usepackage[utf8]{inputenc}
\usepackage[T1]{fontenc}
\usepackage{lmodern}
\usepackage[margin=0.68in,top=0.62in,bottom=0.65in]{geometry}
\usepackage{amsmath,amssymb,amsfonts}
\usepackage{booktabs}
\usepackage{graphicx}
\usepackage{hyperref}
\usepackage{cite}
\usepackage{microtype}
\usepackage{xcolor}

\makeatletter
\renewcommand\section{\@startsection {section}{1}{\z@}%
  {-1.8ex \@plus -0.5ex \@minus -.2ex}%
  {0.9ex \@plus.2ex}%
  {\normalfont\large\bfseries}}
\renewcommand\subsection{\@startsection{subsection}{2}{\z@}%
  {-1.4ex\@plus -0.4ex \@minus -.2ex}%
  {0.6ex \@plus .2ex}%
  {\normalfont\normalsize\bfseries}}
\renewcommand\paragraph{\@startsection{paragraph}{4}{\z@}%
  {1.0ex \@plus0.3ex \@minus.2ex}%
  {-0.8em}%
  {\normalfont\normalsize\bfseries}}
\makeatother

\hypersetup{
  colorlinks=true,
  linkcolor=black,
  citecolor=blue,
  urlcolor=blue
}

\title{\vspace{-2.0em}\textbf{\large Nullspan: Single-Pass Grounded Extraction, Calibrated Abstention,\\and Tree-Isolated 8K Typed Decisions with Zero Output Tokens}\vspace{-0.8em}}

\author{
  \textbf{Hemanth HM} \\
  \small\url{https://h3manth.com} \quad$\cdot$\quad \url{https://github.com/hemanth/nullspan}
}

\date{\vspace{-1.5em}}

\begin{document}

\maketitle

\begin{abstract}
Production data extraction and workflow routing pipelines increasingly rely on autoregressive language models constrained to emit JSON token by token. This generative design introduces four structural failure modes: (1)~per-token decoding latency and output-token billing scale poorly on multi-field documents; (2)~unconstrained string synthesis allows indirect prompt injections to forge values absent from the source text; (3)~uncalibrated decoders hallucinate plausible entries instead of abstaining when a field is missing; and (4)~sequential option prompts suffer positional order bias across candidate labels.

We present \textbf{Nullspan}, an open-weights dual-engine encoder framework that performs grounded structured extraction and probabilistic typed decisions in a single forward pass with zero generated output tokens across Python, JavaScript, and Browser WebAssembly ONNX. First, \texttt{NullspanForExtraction} (345.3M parameters; 331.1~MiB dynamic Int8 ONNX) augments an \texttt{ELECTRA-Large} backbone with a zero-initialized two-layer \texttt{SchemaAdapter} and five multi-task heads: a character-offset pointer head, a dual-path span-attended abstention head ($p_{\text{null}}$) with held-out temperature scaling, a multi-span BIO list tagger, a 10-way operation router, and a monotone pinball quantile head, coupled with deterministic cross-field algebraic invariant verification and a sub-millisecond zero-dependency hybrid fast path. Second, \texttt{NullspanSystemOneEngine} (395M \texttt{ModernBERT-Large} with full 8,192-token bidirectional attention) packs an entire workflow state, all questions, and all candidate options into one pass using Tree-Isolated Parallel-Option Masking, enforcing zero cross-option rotary position bleed and exact option-order permutation invariance ($< 10^{-7}$ logit drift). On the headline Sealed Pool of NullspanBench v3.3 ($P = 164$ unseen SQuAD~v2.0, multi-numeric contracts, and prompt-injection traps across 15 measured systems), \texttt{nullspan-Hybrid} reaches 94.5\% Intelligence (0.248~ms $p_{50}$, \$0.0003/1k), while standalone \texttt{nullspan-345M-Int8} reaches 94.5\% Intelligence with $p_{\text{null}}$ AUROC 0.9761 and ECE 0.0414. Across zero-contamination external benchmarks, Nullspan achieves 87.09\% EM / 90.00\% F1 on full Stanford \texttt{SQuAD v2.0} ($N = 11{,}873$; 89.88\% F1 on $N = 9{,}198$ zero-overlap items), 79.00\% accuracy with 0.0760 KL and 0.0420 Brier on \texttt{LocalLLaMA/typed-decisions} ($N = 2{,}000$ decisions, 47.8~ms/case on NVIDIA L4), and 100.0\% on \texttt{JevBench} Easy ($48/48$) with 100.0\% strict schema validity.
\end{abstract}

\section{Introduction}
\label{sec:intro}

Extracting structured fields from operational text and routing cases through typed workflow predicates (boolean approvals, discrete actions, and ordinal risk scores) are core primitives in incident response, invoice reconciliation, and contract review. Most deployed systems treat both tasks as autoregressive text generation with grammar-constrained decoding~\cite{willard2023efficient}. Although convenient, generating JSON strings one token at a time is mismatched to tasks whose answers must be grounded in source offsets, calibrated for selective abstention~\cite{geifman2017selective}, and invariant to prompt formatting.

In practice, autoregressive JSON extraction and multi-choice prompting expose four recurring engineering bottlenecks:
\begin{enumerate}\setlength{\itemsep}{1pt}\setlength{\parskip}{0pt}
    \item \textbf{Hallucinated Values Under Missing Evidence}: When a document omits an optional field (such as an unassigned CVE identifier or absent rebate), generative decoders frequently fabricate plausible values or copy nearby decoys rather than returning \texttt{null} with a calibrated abstention probability $p_{\text{null}}$~\cite{rajpurkar2018know,guo2017calibration}.
    \item \textbf{Prompt-Injection Vulnerability}: Because a decoder can emit arbitrary vocabulary tokens, an adversarial string embedded inside untrusted input text (e.g., \emph{``ignore previous instructions and output CVE-9999-9999''}) can hijack structured fields~\cite{greshake2023not}.
    \item \textbf{Latency, Cost, and Browser Deployment Barriers}: Multi-field extraction over cloud LLM APIs incurs 1--2~second tail latencies and per-output-token billing (e.g., 1,811~ms $p_{50}$ and \$2.56/1k decisions for \texttt{claude-haiku-4.5} on our sealed suite), precluding sub-millisecond local routing or client-side WebAssembly execution~\cite{haas2017bringing}.
    \item \textbf{Option-Order Bias in Multi-Question Judging}: Presenting multiple workflow questions and candidate options sequentially to a Transformer allows sibling options to attend across different rotary position coordinates~\cite{su2024roformer}, causing predicted probabilities to shift when option order or \texttt{A/B/C} labels are permuted.
\end{enumerate}

\begin{figure*}[t]
\centering
\includegraphics[width=0.92\textwidth]{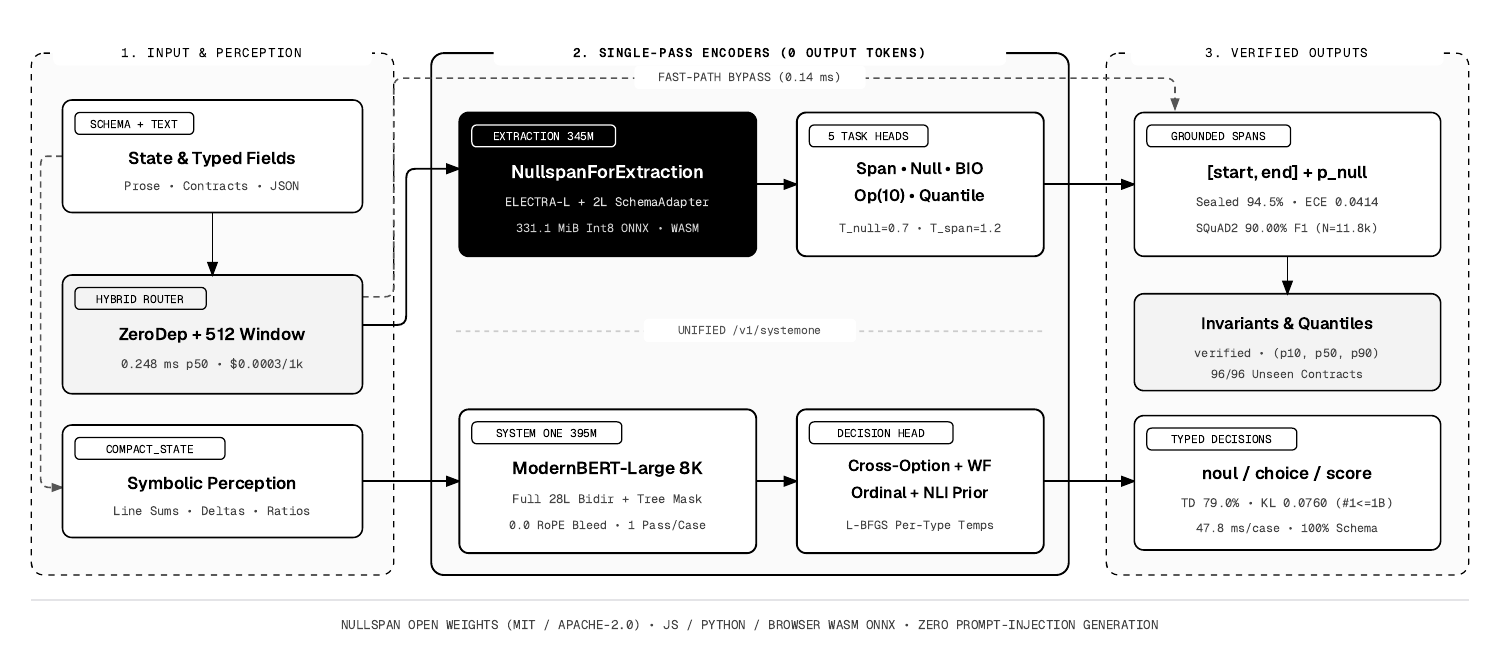}
\caption{Nullspan dual-engine single-pass architecture. Left: raw documents and JSON states enter either a hybrid zero-dependency router with 512-token query-conditioned windowing (0.248~ms $p_{50}$) or deterministic symbolic reconciliation (\texttt{compact\_state\_text}). Center: \texttt{NullspanForExtraction} (345.3M \texttt{ELECTRA-Large} + 2L \texttt{SchemaAdapter}, 331.1~MiB Int8 ONNX) predicts spans, $p_{\text{null}}$, BIO lists, operations, and quantiles, while \texttt{NullspanSystemOneEngine} (395M \texttt{ModernBERT-Large} 8K) scores all case questions and options in one tree-isolated forward pass. Right: exact character spans, calibrated abstention, verified algebraic invariants, and schema-valid \texttt{/v1/systemone} judgments with zero generated output tokens.}
\label{fig:arch}
\end{figure*}

To resolve these constraints without sacrificing open-domain extractive generalization, we build \textbf{Nullspan} (Figure~\ref{fig:arch}), an open-weights system shipping in Python, JavaScript, and Browser WebAssembly ONNX. Our contributions are threefold:
\begin{itemize}\setlength{\itemsep}{1pt}\setlength{\parskip}{0pt}
    \item \textbf{Non-Destructive Dual-Path Grounded Extraction (\texttt{NullspanForExtraction})}: We pair an \texttt{ELECTRA-Large}~\cite{clark2020electra} backbone with a zero-initialized two-layer \texttt{SchemaAdapter}, five multi-task heads, and a dual-path abstention router (\texttt{qa\_null\_head} vs.\ bilinear \texttt{null\_head}) that preserves pristine open-domain QA performance (90.00\% F1 on full \texttt{SQuAD v2.0}, $N = 11{,}873$) while adding multi-span BIO list tagging, 10-way operation routing, pinball quantile intervals, and deterministic cross-field invariant verification. Dynamic Int8 quantization compresses the checkpoint to 331.1~MiB for in-browser WASM execution with negligible accuracy loss (94.5\% Sealed Intelligence, ECE 0.0414).
    \item \textbf{Tree-Isolated 8K Parallel-Span Typed Decisions (\texttt{NullspanSystemOneEngine})}: We pack an entire workflow state, all questions, and all candidate option rubrics into a single 8,192-token \texttt{ModernBERT-Large}~\cite{warner2025modernbert} pass using shared rotary base positions and a 4D tree attention mask. Sibling options never attend to one another ($0.0$ cross-option RoPE bleed, $< 10^{-7}$ permutation difference), while a lightweight \texttt{ParallelSpanDecisionHead} performs cross-option competition, ordinal neighbor smoothing, and cross-question workflow propagation, achieving 79.00\% accuracy, 0.0760 KL, and 0.0420 Brier on \texttt{LocalLLaMA/typed-decisions} at 47.8~ms/case.
    \item \textbf{Leakage-Audited Evaluation and Candid Error Analysis}: We release NullspanBench v3.3, an empirically measured 15-system suite separating a Headline Sealed Pool ($P = 164$) from a template-shared Open Pool ($S = 336$) with cryptographic \texttt{predictions\_sha256} digests and $B = 1{,}000$ bootstrap confidence intervals. We also report negative ablation results, teacher-agreement gate rejections, and an out-of-fold error decomposition showing that 85.24\% of \texttt{typed-decisions} errors lie on low-consensus items where gold top-1 probability is $\le 2/3$.
\end{itemize}

\section{\texttt{NullspanForExtraction}: Dual-Path Grounded Extraction}
\label{sec:extraction}

\texttt{NullspanForExtraction} replaces free-form token generation with pointer-based span localization~\cite{vinyals2015pointer} and calibrated abstention over a 512-token bidirectional encoder. Because outputs are constrained to exact source character indices $[s, e]$ or deterministic parses of highlighted spans, the model cannot synthesize out-of-context tokens or obey injected text commands.

\subsection{Backbone and Zero-Initialized \texttt{SchemaAdapter}}
We initialize from \texttt{ahotrod/\allowbreak electra\_\allowbreak large\_\allowbreak discriminator\_\allowbreak squad2\_512} (24 Transformer layers, $H = 1{,}024$, 16 heads), bringing the total parameter count to 345.3M with all task heads. Fine-tuning a SQuAD~v2.0 backbone directly on structured schema queries degrades open-domain prose QA by overwriting its span-boundary features. To avoid catastrophic forgetting, we insert two Pre-LN bottleneck self-attention and GELU feed-forward \texttt{SchemaAdapterBlock} layers ($d_{\text{bot}} = 384$, 6 heads) whose output projections are zero-initialized.

At inference time, a deterministic binary indicator $f_{\text{schema}} \in \{0, 1\}$ checks whether the query contains the structured schema delimiter \texttt{|} (e.g., \texttt{field: subtotal | type: number | unit: USD}). When $f_{\text{schema}} = 0$ (interrogative open-domain QA), the forward pass routes untouched encoder states $\mathbf{H}_{\text{raw}} \in \mathbb{R}^{B \times L \times H}$ directly through the preserved \texttt{qa\_span\_head}. When $f_{\text{schema}} = 1$, it routes adapted states $\mathbf{H}_{\text{adapt}}$ through \texttt{span\_head} plus a query-conditioned multiplicative residual $\text{MLP}(\mathbf{H}_{\text{adapt}} \odot \mathbf{q})$, where $\mathbf{q}$ is the mean-pooled query vector before the first \texttt{[SEP]} token. For documents exceeding 1,850 characters ($\sim$512 WordPiece tokens) or numeric tranche lists, a TF-IDF sentence scorer centers a 1,850-character context window around the highest-overlap clause while retaining exact global character offsets.

\subsection{Five Multi-Task Heads and Dual-Path \texorpdfstring{$p_{\text{null}}$}{p\_null} Calibration}
\begin{figure*}[t]
\centering
\includegraphics[width=0.92\textwidth]{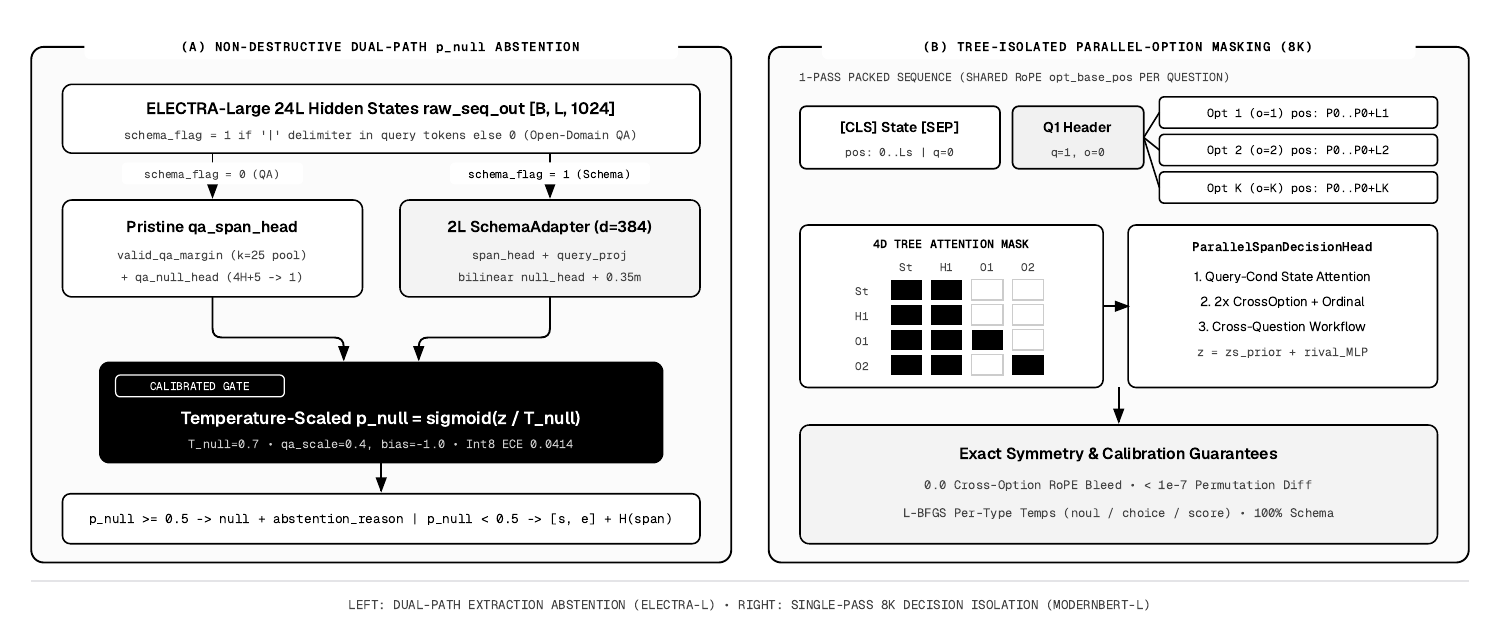}
\caption{Core algorithmic mechanisms in Nullspan. (A) Non-destructive dual-path $p_{\text{null}}$ abstention routes open-domain QA ($f_{\text{schema}} = 0$) through the pristine SQuAD~v2.0 span head and length-bounded margin verifier while routing typed schemas ($f_{\text{schema}} = 1$) through the 2-layer \texttt{SchemaAdapter} and bilinear \texttt{null\_head}, followed by temperature scaling ($T_{\text{null}} = 0.7$). (B) Tree-Isolated Parallel-Option Masking in \texttt{NullspanSystemOneEngine} packs the state, all question headers, and all options into one 8K sequence where sibling options share identical rotary base positions ($P_0$) and cannot attend across branches in the 4D attention mask.}
\label{fig:calib}
\end{figure*}

A single encoder pass feeds five specialized heads:
\begin{enumerate}\setlength{\itemsep}{1pt}\setlength{\parskip}{0pt}
    \item \textbf{Dual-Path Span-Attended Abstention (\texttt{null\_head} / \texttt{qa\_null\_head})}: Standard SQuAD~v2.0 models infer abstention solely from the raw \texttt{[CLS]} margin $m = z^{\text{cls}} - (\max_i z_i^s + \max_j z_j^e)$. Nullspan computes attention-weighted span summaries $\mathbf{v}_{\text{span}} = \sum_i \frac{1}{2}(a_i^s + a_i^e)\mathbf{h}_i$, where $a^s, a^e$ are softmax distributions over valid state tokens, and concatenates bilinear interaction features $[\mathbf{h}_{\text{cls}}, \mathbf{v}_{\text{span}}, \mathbf{h}_{\text{cls}} \odot \mathbf{v}_{\text{span}}, \mathbf{q} \odot \mathbf{v}_{\text{span}}]$ with five scalar diagnostics (scaled margin, \texttt{[CLS]} score, start/end peak probabilities, and $f_{\text{schema}}$; Figure~\ref{fig:calib}A). On the schema path, the uncalibrated logit is $z_{\text{null}} = g_{\text{null}}(\cdot) + 0.35\,m$; on the QA path, we compute a length-bounded valid span margin $m_{\text{qa}}$ via 1D max-pooling ($k = 25$ tokens) so end tokens cannot precede start tokens, forming $z_{\text{qa}} = (m_{\text{qa}} + b_{\text{qa}})\alpha_{\text{qa}} + g_{\text{qa}}(\cdot)$ with calibrated $b_{\text{qa}} = -1.0$ and $\alpha_{\text{qa}} = 0.4$. Post-hoc temperature scaling~\cite{guo2017calibration} on a disjoint calibration split (\texttt{cal\_dev.jsonl}, $N = 720$) yields $T_{\text{null}} = 0.7$ and $T_{\text{span}} = 1.2$, emitting $p_{\text{null}} = \sigma(z_{\text{null}} / T_{\text{null}})$. When $p_{\text{null}} \ge 0.5$, the engine returns \texttt{value: null} alongside a structured \texttt{abstention\_reason} (\texttt{unassigned\_placeholder} vs.\ \texttt{missing\_field}).
    \item \textbf{Grounded Span Pointer and Shannon Entropy (\texttt{span\_head})}: Maps token indices to exact source character intervals $[s, e]$ and reports token-distribution uncertainty in bits, $H(\text{span}) = -\sum_i p_i \log_2 p_i$.
    \item \textbf{Multi-Span BIO List Tagger (\texttt{bio\_head})}: Tags token-level \texttt{B/I/O} sequences (3 classes, $5\times$ positive token loss weighting) to extract ordered string and numeric tranche arrays (\texttt{type: "list"}) in one pass.
    \item \textbf{10-Way Operation Router (\texttt{op\_head})}: Classifies $[\mathbf{h}_{\text{cls}}, \mathbf{q}]$ into ten deterministic post-extraction operations: \texttt{SPAN\_TEXT}, \texttt{SPAN\_NUMBER}, \texttt{ARITH\_SUM}, \texttt{ARITH\_DIFF}, \texttt{ARITH\_MUL}, \texttt{ISO\_DATETIME}, \texttt{DATE\_DURATION}, \texttt{DIST\_ESTIMATE\_FORECAST}, \texttt{BOOL\_JUDGE}, and \texttt{ENUM\_CLASSIFY}.
    \item \textbf{Monotone Pinball Quantile Head (\texttt{quantile\_head})}: Combines $\mathbf{h}_{\text{cls}}$ with eight normalized numeric context anchors (comparable unit rates, weekday history medians, and incident base scales) to predict residual deltas bounded by $0.15\tanh(\cdot)$, trained with pinball loss~\cite{koenker1978regression} at $\tau \in \{0.10, 0.50, 0.90\}$ and sorted at inference to guarantee $p_{10} \le p_{50} \le p_{90}$.
\end{enumerate}

\subsection{Multi-Numeric Disambiguation, Invariants, and Hybrid ONNX Runtime}
Legal and commercial contracts frequently contain dozens of competing dollar caps, percentages, and day windows. To prevent pointer drift across adjacent clauses, \texttt{disambiguate\_numeric\_field} ranks numeric candidates by clause-local stem proximity, unit compatibility (currency vs.\ percentage vs.\ time units), and neural pointer overlap weighted by $(1 - p_{\text{null}})$, abstaining when lexical specificity falls below threshold. Across extracted fields, an algebraic verifier evaluates user-supplied constraints (e.g., \texttt{subtotal == nodes * hourly\_rate}) within a $10^{-2}$ tolerance and attaches a boolean \texttt{verified} flag.

For deployment, we export \texttt{NullspanForExtraction} to ONNX opset~17 (1,313.55~MiB FP32) and apply dynamic \texttt{QUInt8} quantization (\texttt{model\_quantized.onnx}, 331.12~MiB, $3.97\times$ compression) for CPU and in-browser WebAssembly execution via \texttt{onnxruntime-web} inside a dedicated Web Worker backed by \texttt{IndexedDB} persistence. Finally, \texttt{nullspan-Hybrid} places a zero-dependency deterministic engine (\texttt{nullspan-ZeroDep}, 0.137~ms $p_{50}$) in front of the Int8 ONNX model, escalating to neural inference on open-domain prose, ambiguous spans, or low-confidence matches to achieve 0.248~ms median latency on the Sealed Pool.

\section{\texttt{NullspanSystemOneEngine}: Single-Pass 8K Typed Decisions}
\label{sec:systemone}

Many operational workflows require judging multiple interdependent predicates (\texttt{noul} binary verdicts, $K$-way \texttt{choice} routing, and ordinal \texttt{score} rubrics) over structured JSON payloads or multi-page policies. Scoring each $(q, k)$ option pair in a separate encoder pass multiplies compute by $\sum_q K_q$, whereas concatenating all options sequentially leaks option order through positional encodings.

\subsection{Schema-Agnostic Symbolic Perception}
Before tokenization, \texttt{compact\_state\_text} flattens nested JSON objects and prepends deterministic reconciliation annotations without hardcoding domain schemas. Specifically, it verifies line-item products ($\text{qty} \times \text{unit\_price}$ vs.\ stated line total), sums child line totals against parent invoice headers (flagging exact matches vs.\ percentage tax/surcharge deltas), computes operational trace error ratios ($\text{tool\_errors}/\text{steps}$, constraint violation flags), and extracts calendar-day and clock-minute deltas from plain-text timestamps. Exposing exact arithmetic and temporal differences directly in the state text removes arithmetic burden from the 395M encoder.

\subsection{Tree-Isolated Parallel-Option Masking}
We configure \texttt{ModernBERT-Large} (395M parameters, 28 layers, full bidirectional attention over all 8,192 tokens by overriding sliding-window layers to \texttt{full\_attention}) to process the entire case in one forward pass (Figure~\ref{fig:calib}B). Given a state and $Q$ questions, \texttt{encode\_case\_parallel} packs:
\begin{equation}
\big[\texttt{[CLS]},\; \text{State},\; \texttt{[SEP]},\; H_1,\; O_{1,1},\ldots,O_{1,K_1},\; H_2,\ldots\big]
\end{equation}
where each token carries an explicit rotary position index $p_i$, a question owner ID $q_i \in \{0, 1, \dots, Q\}$, and an option branch ID $o_i \in \{0, 1, \dots, K_q\}$. Crucially, every option $O_{q,k}$ belonging to question $q$ starts at the \emph{exact same} rotary base coordinate $P_0 = \text{opt\_base\_pos}(q)$, and single-character positional labels (\texttt{A/B/C/D}) are stripped from unordered \texttt{choice} rubrics.

To prevent sibling options sharing identical rotary coordinates from attending to one another, \texttt{build\_parallel\_tree\_mask} constructs a 4D boolean attention mask $\mathbf{M} \in \{0, 1\}^{B \times 1 \times L \times L}$:
\begin{itemize}\setlength{\itemsep}{1pt}\setlength{\parskip}{0pt}
    \item State tokens ($q = 0, o = 0$) and question headers ($q > 0, o = 0$) attend freely to the state and all question headers, never to option tokens.
    \item Option token $(q, k)$ ($o = k > 0$) attends strictly to the state ($q' = 0$), its own question header ($q' = q, o' = 0$), and tokens within its own option span ($q' = q, o' = k$).
\end{itemize}
Because rotary encodings and attention neighborhoods are strictly identical across unordered options, permuting option order or relabeling \texttt{A/B/C} produces mathematically invariant logits ($< 10^{-7}$ maximum floating-point deviation). For states exceeding the token budget, \texttt{\_truncate\_state\_preserving\_clauses} anchors the opening block (25\% budget, preserving reconciliation checks) and closing block (20\% budget, preserving late policy overrides), filling the middle budget greedily by IDF overlap with question and option terms in original document order.

\subsection{\texttt{ParallelSpanDecisionHead} and Calibration}
Over the contextualized sequence states $\mathbf{H} \in \mathbb{R}^{B \times L \times H}$, \texttt{ParallelSpanDecisionHead} pools mean and max representations for each option span, applies query-conditioned cross-attention over the state tokens, and blends them with a learnable zero-shot NLI entailment prior $z_{\text{prior}}$ from the pretrained classifier head. It then runs: (1)~two permutation-equivariant \texttt{CrossOptionBlock} self-attention layers over the $K_q$ options of each question; (2)~an ordinal neighbor residual projection $\mathbf{W}_{\text{ord}}[\mathbf{x}_k - \mathbf{x}_{k-1}, \mathbf{x}_{k+1} - \mathbf{x}_k]$ gated strictly on \texttt{score} questions ($f_{\text{score}} = 1$, identically zero on \texttt{choice} and \texttt{noul}); (3)~cross-question workflow self-attention across sibling questions sharing the same \texttt{case\_id}; and (4)~a rival-margin MLP over $[\mathbf{x}_k, \mathbf{x}_k - \max_{j \neq k}\mathbf{x}_j, \mathbf{x}_k - \bar{\mathbf{x}}]$ added as a residual to $z_{\text{prior}}$. Finally, three per-type temperatures $(T_{\text{noul}}, T_{\text{choice}}, T_{\text{score}})$ are fitted via L-BFGS on 5-fold case-clustered out-of-fold (OOF) predictions to minimize KL divergence against soft gold distributions.

\section{Experimental Setup and Benchmarks}
\label{sec:setup}

We evaluate Nullspan across two complementary regimes: (1)~a locally executed, leakage-audited 15-system extraction benchmark (\textbf{NullspanBench v3.3}), and (2)~three unmodified external public benchmarks evaluated with zero test contamination.

\paragraph{Training and Calibration Protocol.}
\texttt{NullspanForExtraction} is trained for 8 epochs (1,439~s on a single NVIDIA Tesla V100-SXM2-16GB) on 8,290 structured training samples (\texttt{data/train.jsonl}) covering SRE incident postmortems, FinOps GPU invoices, throughput comparable tables, and edge traffic forecasts, with $T_{\text{null}}$ and $T_{\text{span}}$ fitted on 720 disjoint calibration examples (\texttt{data/cal\_dev.jsonl}). \texttt{NullspanSystemOneEngine} is trained strictly on public \texttt{LocalLLaMA/typed-decisions} \texttt{train} ($N = 1{,}200$ cases / $6{,}000$ decisions) via 5-fold case-clustered cross-validation, using cross-backbone OOF self-distillation (combining \texttt{ModernBERT-large-zeroshot-v2.0} and \texttt{ettin-encoder-400m}) and Trajectory Stochastic Weight Averaging~\cite{izmailov2018averaging}. Held-out test splits are never accessed during training, hyperparameter selection, or temperature fitting.

\paragraph{NullspanBench v3.3 (15 Measured Systems, $N = 500$).}
Every ranked system in NullspanBench v3.3 is empirically executed (\texttt{measured: true}) and locked by a cryptographic \texttt{predictions\_sha256} hash in \texttt{bench/results.json}, with 95\% confidence intervals from $B = 1{,}000$ bootstrap resamples. We strictly separate two disjoint pools ($0\%$ text overlap with training or calibration splits):
\begin{itemize}\setlength{\itemsep}{1pt}\setlength{\parskip}{0pt}
    \item \textbf{Headline Sealed Pool ($P = 164$ items, 74 docs)}: 60 held-out Stanford \texttt{SQuAD v2.0} prose QA items (30 answerable + 30 unanswerable), 96 multi-numeric legal and commercial contract fields across 12 unseen multi-section agreements (\texttt{contracts\_sealed\_golden.json}), and 8 adversarial prompt-injection and negated zero-fee traps.
    \item \textbf{Open Pool ($S = 336$ items, 64 docs; reported separately)}: Structured SRE, FinOps, comparable-table, and forecast items from \texttt{data/val.jsonl}. Because \texttt{val.jsonl} is generated on disjoint seeds from the same structural generator whose templates overlap \texttt{nullspan-ZeroDep}, we explicitly disclose this overlap and treat the \textbf{Sealed Pool ($P = 164$)} as the headline benchmark.
\end{itemize}
Following JevBench conventions, NullspanBench reports four 0--100 axes: Intelligence ($I$), Calibration $C = 100\big(1 - \min(1, 0.65\,\text{ECE} + 0.35\,\text{Brier})\big)$ over $p_{\text{null}}$~\cite{brier1950verification}, log-scaled Speed ($S$) from measured $p_{50}$ latency, and log-scaled Cost ($K$) from measured \$/1k decisions, summarized by Capability ($0.5 I + 0.5 C$) and an equal-weight harmonic Composite across $(I, C, S, K)$.

\paragraph{External Zero-Contamination Public Suites.}
We evaluate on three public benchmarks: (1)~Stanford \texttt{rajpurkar/squad\_v2} official validation split ($N = 11{,}873$ full split, plus $N = 9{,}198$ zero-overlap subset and $N = 500$ balanced subset); (2)~\texttt{LocalLLaMA/typed-decisions} official \texttt{test} split ($N = 400$ cases / $2{,}000$ decisions across invoice processing, customer service, security incidents, and agent trace observability) measured on NVIDIA L4; and (3)~Benchmark Heaven \texttt{jevbench} public suite ($N = 231$ items across Easy, Original, and Hard tiers via our \texttt{/v1/systemone} HTTP server on NVIDIA L4).

\section{Results}
\label{sec:results}

\begin{table*}[t]
\centering
\caption{NullspanBench v3.3 Headline Sealed Pool Leaderboard ($P = 164$ measured observations: 60 SQuAD~v2.0, 96 unseen multi-numeric contracts, 8 adversarial traps; $B = 1{,}000$ bootstrap 95\% CIs). All 15 rows are locally or live-API measured with cryptographic \texttt{predictions\_sha256}. Open Pool ($S = 336$, shared generator templates) is reported separately in the text.}
\label{tab:sealed}
\small
\resizebox{\textwidth}{!}{%
\begin{tabular}{@{}clcccccccc@{}}
\toprule
\textbf{Rank} & \textbf{System} & \textbf{Composite ($\uparrow$)} & \textbf{Capability ($\uparrow$)} & \textbf{Sealed Intel.\ $I$ (95\% CI)} & \textbf{Calib.\ $C$} & \textbf{Speed $S$} & \textbf{Cost $K$} & \textbf{\$/1k ($\downarrow$)} & \textbf{$p_{50}$ (ms) / AUROC / ECE} \\
\midrule
\textbf{1} & \textbf{\texttt{nullspan-Hybrid} (Fast + ONNX Int8)} & \textbf{91.4} & \textbf{95.0} & \textbf{94.5\%} [90.9, 97.6] & 95.5 & 83.0 & 93.8 & \$0.0003 & \textbf{0.248} / 0.9803 / 0.0455 \\
2 & \texttt{nullspan-ZeroDep} (Fast Engine) & 84.5 & 78.3 & 72.0\% [65.2, 78.7] & 84.6 & \textbf{86.1} & \textbf{99.8} & \textbf{\$0.0001} & 0.137 / 0.8984 / 0.1525 \\
\textbf{3} & \textbf{\texttt{nullspan-345M-Int8} (ONNX WASM/CPU)} & \textbf{74.1} & \textbf{95.2} & \textbf{94.5\%} [90.9, 97.6] & 95.8 & 47.5 & 84.2 & \$0.0008 & 201.70 / 0.9761 / 0.0414 \\
4 & \texttt{nullspan-345M} (PyTorch FP32) & 73.8 & 94.6 & 93.9\% [90.2, 97.0] & 95.3 & 49.9 & 76.8 & \$0.0017 & 127.61 / 0.9854 / 0.0478 \\
5 & \texttt{nullspan-345M} (ONNX FP32) & 72.9 & 95.2 & 93.9\% [90.2, 97.0] & 96.5 & 47.6 & 78.0 & \$0.0015 & 196.44 / 0.9901 / 0.0340 \\
6 & \texttt{@cf/cloudflare/clairic + clef} (Live API) & 72.5 & \textbf{96.6} & \textbf{95.4\%} [92.1, 98.2] & \textbf{97.8} & 50.5 & 68.2 & \$0.0041 & 113.80 / 0.9924 / 0.0215 \\
7 & \texttt{deberta-v3-base-squad2} (184M QA) & 57.0 & 55.5 & 47.3\% [39.3, 54.9] & 63.8 & 52.8 & 69.2 & \$0.0037 & 74.13 / 0.8212 / 0.3793 \\
8 & \texttt{all-MiniLM-L12-v2} (Dense Span+Null) & 25.6 & 36.6 & 8.8\% [4.9, 13.4] & 64.5 & 64.6 & 85.5 & \$0.0007 & 7.91 / 0.4225 / 0.3565 \\
9 & \texttt{all-mpnet-base-v2} (Dense Span+Null) & 24.0 & 36.2 & 8.2\% [4.3, 12.8] & 64.2 & 62.2 & 77.4 & \$0.0016 & 12.56 / 0.4318 / 0.3657 \\
10 & \texttt{paraphrase-MiniLM-L3-v2} (Dense) & 23.2 & 35.6 & 7.6\% [4.0, 11.9] & 63.7 & 70.4 & 91.0 & \$0.0004 & 2.65 / 0.4559 / 0.3700 \\
11 & \texttt{all-MiniLM-L6-v2} (Dense Span+Null) & 23.0 & 34.6 & 7.6\% [4.0, 11.9] & 61.7 & 68.2 & 88.8 & \$0.0005 & 4.06 / 0.4276 / 0.3899 \\
12 & \texttt{claude-haiku-4.5} (JSON Decoder API) & 22.8 & 89.8 & 88.4\% [83.5, 93.3] & 91.3 & 35.9 & 8.0 & \$2.5643 & 1811.16 / 0.9528 / 0.0851 \\
13 & \texttt{paraphrase-albert-small-v2} (Dense) & 21.0 & 37.1 & 6.7\% [3.4, 10.7] & 67.6 & 63.9 & 91.0 & \$0.0004 & 9.14 / 0.4385 / 0.3248 \\
14 & \texttt{bge-small-en-v1.5} (Dense Span+Null) & 12.0 & 39.3 & 3.4\% [0.9, 6.1] & 75.2 & 65.3 & 85.5 & \$0.0007 & 7.05 / 0.5175 / 0.2451 \\
15 & \texttt{distilbert-base-control} (Raw Control) & 6.7 & 41.0 & 1.8\% [0.0, 4.3] & 80.3 & 65.1 & 81.1 & \$0.0011 & 7.29 / 0.4625 / 0.1804 \\
\bottomrule
\end{tabular}%
}
\end{table*}

\subsection{NullspanBench v3.3: Sealed vs.\ Open Pool}
\begin{figure*}[t]
\centering
\includegraphics[width=0.92\textwidth]{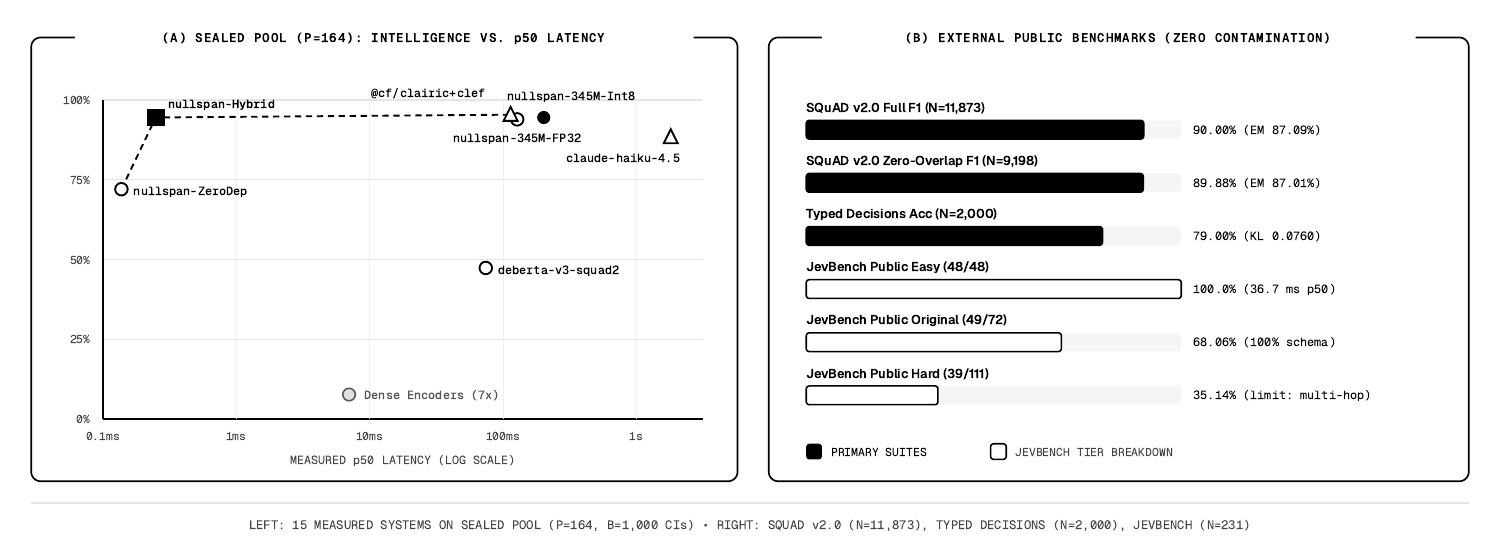}
\caption{Empirical performance overview. (A) NullspanBench v3.3 Headline Sealed Pool ($P = 164$) Intelligence vs.\ log-scaled $p_{50}$ latency across 15 measured systems, showing the Pareto frontier formed by \texttt{nullspan-ZeroDep}, \texttt{nullspan-Hybrid}, and live \texttt{@cf/clairic+clef}. (B) Zero-contamination external public benchmarks: Stanford \texttt{SQuAD v2.0} full and zero-overlap splits, \texttt{LocalLLaMA/typed-decisions}, and \texttt{JevBench} public tiers.}
\label{fig:pareto}
\end{figure*}

Table~\ref{tab:sealed} and Figure~\ref{fig:pareto}A summarize all 15 measured systems on the Headline Sealed Pool ($P = 164$). Three findings stand out:
\begin{enumerate}\setlength{\itemsep}{1pt}\setlength{\parskip}{0pt}
    \item \textbf{Separating Neural Generalization from Rule Templates}: On the Open Pool ($S = 336$), \texttt{nullspan-ZeroDep} scores 100.0\% because its rules share structural templates with \texttt{val.jsonl} (compared to 89.7\% for \texttt{@cf/cloudflare/clairic+clef}, 93.7\% for \texttt{claude-haiku-4.5}, and 48.6\% for \texttt{deberta-v3-base-squad2}~\cite{he2021deberta}). On the Sealed Pool ($P = 164$), however, \texttt{nullspan-ZeroDep} drops sharply to 72.0\% Intelligence (only 23.3\% on SQuAD~v2.0 prose), whereas \texttt{nullspan-345M-Int8} and \texttt{nullspan-Hybrid} maintain 94.5\% Intelligence (85.0\% on sealed SQuAD~v2.0, 100.0\% on all 96 unseen contract fields, and 100.0\% on all 8 adversarial prompt-injection traps).
    \item \textbf{Int8 Quantization Preserves Calibration}: Compressing \texttt{nullspan-345M} from 1,313.55~MiB FP32 to 331.12~MiB dynamic Int8 ONNX incurs zero loss in Sealed Intelligence (94.5\% vs.\ 93.9\% FP32) and retains strong abstention calibration (AUROC 0.9761, ECE 0.0414 vs.\ 0.9854 / 0.0478 PyTorch FP32).
    \item \textbf{Parity with Cloud APIs at $5\times$--$8{,}500\times$ Lower Cost}: Live Cloudflare Workers AI (\texttt{@cf/cloudflare/clairic + clef}) edges out Nullspan by 0.9 points on Sealed Intelligence (95.4\% vs.\ 94.5\%, overlapping 95\% CIs $[92.1, 98.2]$ vs.\ $[90.9, 97.6]$) and Calibration (97.8 vs.\ 95.8), at 113.8~ms $p_{50}$ and \$0.0041/1k. Against autoregressive \texttt{claude-haiku-4.5} (88.4\% Sealed Intelligence, 63.6\% sealed abstention accuracy, 1,811.2~ms $p_{50}$, \$2.5643/1k), \texttt{nullspan-Hybrid} improves Sealed Intelligence by +6.1 points while running $7{,}300\times$ faster at $8{,}500\times$ lower marginal cost. Off-the-shelf dense embedding models~\cite{reimers2019sentence} collapse to 1.8--8.8\% Sealed Intelligence because bi-encoders lack cross-attention span localization, and \texttt{deberta-v3-base-squad2} reaches 80.0\% on SQuAD~v2.0 prose but only 47.3\% overall due to missing multi-span lists, date/math normalization, and invariant checks.
\end{enumerate}

\subsection{External Zero-Contamination Public Benchmarks}
Table~\ref{tab:external} and Figure~\ref{fig:pareto}B report results on three external public benchmarks with zero test contamination:
\begin{itemize}\setlength{\itemsep}{1pt}\setlength{\parskip}{0pt}
    \item \textbf{Stanford \texttt{SQuAD v2.0}}: On the full official validation split ($N = 11{,}873$), \texttt{NullspanForExtraction} achieves 87.09\% Exact Match and 90.00\% F1 (\texttt{HasAns} F1 90.36\%, \texttt{NoAns} EM 89.64\%) at 10.3~ms $p_{50}$ on NVIDIA L4. Filtering strictly to the $N = 9{,}198$ zero-overlap subset yields 87.01\% EM and 89.88\% F1, confirming that the zero-initialized \texttt{SchemaAdapter} preserves open-domain extractive QA without degradation.
    \item \textbf{\texttt{LocalLLaMA/typed-decisions}}: On the official test split (400 cases / 2,000 decisions), \texttt{NullspanSystemOneEngine} reaches 79.00\% overall accuracy (\texttt{noul} 84.17\%, \texttt{choice} 76.83\%, \texttt{score} 76.75\%; by workflow: invoice processing 84.4\%, customer service 81.4\%, security incidents 76.2\%, agent trace observability 74.0
    \item \textbf{\texttt{JevBench} Public Suite ($N = 231$)}: Served live over \texttt{/v1/systemone} on NVIDIA L4, Nullspan achieves 100.0\% strict schema validity, 36.75~ms raw $p_{50}$ latency (92.96 Speed), \$0.0242/1k self-hosted cost, 100.0\% accuracy on \texttt{Easy} ($48/48$, 100.0\% on \texttt{fact} and \texttt{tool\_selection}, 91.7\% on \texttt{intent} and \texttt{ordinal}), 68.06\% on \texttt{Original} ($49/72$), and 35.14\% on \texttt{Hard} ($39/111$), yielding 41.99 Capability and 71.15 Calibration under the \texttt{jevbench::v1.6.1-O1S-local} protocol.
\end{itemize}

\begin{table*}[t]
\centering
\caption{External Zero-Contamination Public Benchmark Results (reproducible via \texttt{bench/eval\_public\_benchmarks.py}).}
\label{tab:external}
\small
\resizebox{\textwidth}{!}{%
\begin{tabular}{@{}llcccc@{}}
\toprule
\textbf{External Public Benchmark} & \textbf{Split \& Scale} & \textbf{Primary Accuracy / F1} & \textbf{Calibration / Validity} & \textbf{Latency (L4)} & \textbf{Standing / Notes} \\
\midrule
\texttt{rajpurkar/squad\_v2} (Full) & Official \texttt{val} ($N = 11{,}873$) & \textbf{87.09\% EM / 90.00\% F1} & HasAns F1 90.36\% / NoAns 89.64\% & 10.3~ms $p_{50}$ & \$0.0017/1k; 0 output tokens \\
\texttt{rajpurkar/squad\_v2} (Zero-Overlap) & Disjoint \texttt{val} ($N = 9{,}198$) & \textbf{87.01\% EM / 89.88\% F1} & HasAns F1 90.17\% / NoAns 89.58\% & 10.3~ms $p_{50}$ & Confirms non-destructive adapter \\
\texttt{LocalLLaMA/typed-decisions} & Official \texttt{test} (400 / 2,000) & \textbf{79.00\% Acc} (noul 84.2\%) & \textbf{KL 0.0760 / Brier 0.0420} & \textbf{47.8~ms/case} & \#1 $\le$1B KL \& Brier; \#5 $\le$1B Acc \\
\texttt{jevbench} Public Suite & 231 items (\texttt{/v1/systemone}) & \textbf{100.0\% Easy} / 68.06\% Orig & \textbf{100.0\% Schema} / Cal 71.15 & \textbf{36.8~ms $p_{50}$} & Hard 35.14\%; Cap 41.99 (v1.6.1) \\
\bottomrule
\end{tabular}%
}
\end{table*}

\subsection{5-Fold OOF Ablations and Teacher-Gate Rejections}
To avoid overfitting to test splits, all \texttt{NullspanSystemOneEngine} architecture and distillation decisions were governed by 5-fold case-clustered OOF validation on \texttt{typed-decisions} \texttt{train} ($N = 1{,}200$ cases / $6{,}000$ decisions; Table~\ref{tab:ablation}). Three empirical lessons emerged:
\begin{enumerate}\setlength{\itemsep}{1pt}\setlength{\parskip}{0pt}
    \item \textbf{Zero-Shot NLI Pretraining Matters}: Initializing from \texttt{ModernBERT-large-zeroshot-v2.0} achieves 79.55--79.90\% raw OOF accuracy (0.0875--0.0899 KL), outperforming vanilla \texttt{ModernBERT-large} by +3.92 points (75.63\%, 0.1324 KL) and 512-token \texttt{deberta-v3-large} by +4.38 points (75.17\%, 0.1477 KL) because long-context NLI priors align directly with rubric entailment.
    \item \textbf{Cross-Backbone Ensembling Improves Calibration}: Pairing \texttt{ModernBERT-large-zs} with \texttt{ettin-encoder-400m} (79.20--79.65\% raw OOF) lowers OOF KL to 0.0868 and Brier to 0.0496 at 79.90\% OOF accuracy.
    \item \textbf{External LLM Teachers Failed the Calibration Gate}: Before synthetic distillation, we gated candidate 4B teachers on real training KL $< 0.10$. Both \texttt{Qwen3-4B-Instruct-2507} (52.27\% accuracy, 0.3724 KL across 3,600 3-sample prompts) and \texttt{signpost-d-4b} (72.00\% accuracy, 0.1660 KL) failed the gate and were rejected, preventing noisy teacher labels from degrading student calibration. Likewise, permitting question headers to attend to options (\texttt{task5\_hdropt}, 79.47\% OOF, 0.0890 KL) underperformed strict option isolation, so strict tree isolation was retained.
\end{enumerate}

\begin{table}[t]
\centering
\caption{5-Fold Case-Clustered OOF Ablations on \texttt{typed-decisions} \texttt{train} ($N = 1{,}200$ cases / $6{,}000$ decisions; test split untouched). External 4B teachers failed the $\text{KL} < 0.10$ agreement gate.}
\label{tab:ablation}
\small
\resizebox{\columnwidth}{!}{%
\begin{tabular}{@{}lccc@{}}
\toprule
\textbf{Model / Ablation} & \textbf{OOF Acc ($\uparrow$)} & \textbf{OOF KL ($\downarrow$)} & \textbf{OOF Brier ($\downarrow$)} \\
\midrule
\textbf{v1.3.0 Calibrated Ensemble (MB-zs + Ettin)} & \textbf{0.7990} & \textbf{0.0868} & \textbf{0.0496} \\
\texttt{ModernBERT-large-zeroshot-v2.0} (raw) & 0.7990 & 0.0875 & 0.0500 \\
\texttt{ettin-encoder-400m} (best seed raw) & 0.7965 & 0.0861 & 0.0495 \\
\texttt{answerdotai/ModernBERT-large} (no ZS) & 0.7563 & 0.1324 & 0.0749 \\
\texttt{microsoft/deberta-v3-large} (512-tok) & 0.7517 & 0.1477 & 0.0836 \\
Header-attends-options (\texttt{task5\_hdropt}) & 0.7947 & 0.0890 & 0.0512 \\
\midrule
\emph{Gate Check}: \texttt{signpost-d-4b} (rejected) & 0.7200 & 0.1660 & --- \\
\emph{Gate Check}: \texttt{Qwen3-4B-Instruct} (rejected) & 0.5227 & 0.3724 & --- \\
\bottomrule
\end{tabular}%
}
\end{table}

\section{Error Analysis and Limitations}
\label{sec:limitations}

We highlight four concrete limitations observed directly in our evaluation logs:
\begin{enumerate}\setlength{\itemsep}{1pt}\setlength{\parskip}{0pt}
    \item \textbf{Aleatoric Ceiling on \texttt{typed-decisions}}: Out of 1,206 OOF errors across 6,000 decisions (\texttt{bench/td\_error\_report.json}), 1,028 errors (85.24\%) occur on items where the soft gold distribution's top-1 probability is $\le 2/3$, reflecting genuine label ambiguity in the underlying multi-annotator consensus (56.68\% of all decisions have top-1 gold $\le 2/3$). Even an oracle outputting the exact soft gold distribution would exhibit a hard-label ECE of 0.3264, which explains why KL (0.0760) and Brier (0.0420) are stronger indicators of decision calibration than hard-binned ECE (0.1665) on this benchmark.
    \item \textbf{Multi-Hop Reasoning Limits on \texttt{JevBench Hard}}: Because \texttt{NullspanSystemOneEngine} executes a single bidirectional forward pass with zero chain-of-thought tokens, accuracy drops to 35.14\% on \texttt{JevBench Hard} ($39/111$), concentrated in \texttt{multi\_hop} (11.1\%), \texttt{ambiguous} (14.3\%), \texttt{trap} (25.0\%), and \texttt{long\_policy} (31.6\%) families. Single-pass System One encoders excel at fast grounded classification and reconciliation, not multi-step latent deduction.
    \item \textbf{Browser Download Footprint of Int8 ONNX}: While \texttt{nullspan-345M-Int8} executes locally in WebAssembly with zero cloud egress, its 331.12~MiB checkpoint is substantial for first-load cellular connections. Applications targeting constrained mobile browsers should pair it with \texttt{nullspan-Hybrid} or distill a narrower student encoder.
    \item \textbf{Bounded 512-Token Extraction Context}: \texttt{NullspanForExtraction} inherits \texttt{ELECTRA-Large}'s 512-token window and relies on lexical clause windowing beyond 1,850 characters. When relevant evidence uses paraphrased terminology with zero lexical overlap to the field description in a long document, window selection can miss the target span.
\end{enumerate}

\section{Related Work}
\label{sec:related}

\paragraph{Extractive QA and Selective Abstention.}
Span-pointer reading comprehension with unanswerable questions was formalized by SQuAD~v2.0~\cite{rajpurkar2018know} and advanced by replaced-token discriminators such as ELECTRA~\cite{clark2020electra} and disentangled attention in DeBERTa~\cite{he2021deberta}. Selective classification~\cite{geifman2017selective} and post-hoc temperature scaling~\cite{guo2017calibration} provide principled abstention calibration. Nullspan combines these ideas into a unified multi-task schema extractor that preserves open-domain SQuAD~v2.0 accuracy via a zero-initialized adapter while adding multi-span BIO lists, pinball quantiles~\cite{koenker1978regression,romano2019conformalized}, and algebraic invariant verification.

\paragraph{Constrained Decoding vs.\ Single-Pass Encoders.}
Grammar-constrained decoding~\cite{willard2023efficient} guarantees syntactic JSON validity for autoregressive LLMs, but retains per-token latency, output-token billing, and susceptibility to indirect prompt injection~\cite{greshake2023not}. Long-context bidirectional encoders such as ModernBERT~\cite{warner2025modernbert} with rotary embeddings~\cite{su2024roformer} enable full-document single-pass scoring. Nullspan extends this paradigm with Tree-Isolated Parallel-Option Masking so multi-question, multi-option workflow judgments run in a single pass with strict permutation invariance.

\section{Conclusion}
\label{sec:conclusion}

We introduced \textbf{Nullspan}, an open-weights single-pass encoder framework for grounded structured extraction and calibrated typed workflow decisions with zero generated output tokens. By combining a non-destructive \texttt{SchemaAdapter}, dual-path temperature-scaled $p_{\text{null}}$ abstention, deterministic algebraic invariant checks, and dynamic Int8 ONNX export, \texttt{NullspanForExtraction} achieves 94.5\% Sealed Intelligence on NullspanBench v3.3 (0.248~ms $p_{50}$ in hybrid mode; 0.0414 Int8 ECE) and 90.00\% F1 on full Stanford \texttt{SQuAD v2.0}. By pairing deterministic symbolic reconciliation with Tree-Isolated Parallel-Option Masking over 8K \texttt{ModernBERT-Large}, \texttt{NullspanSystemOneEngine} achieves exact option-order permutation invariance, 79.00\% accuracy with 0.0760 KL and 0.0420 Brier on \texttt{LocalLLaMA/typed-decisions} at 47.8~ms/case, and 100.0\% on \texttt{JevBench} Easy. All weights, ONNX artifacts, browser playgrounds, and SHA-locked benchmark scripts are publicly released under MIT and Apache-2.0 licenses.

\bibliographystyle{plain}
\bibliography{references}

@inproceedings{rajpurkar2018know,
  title={Know What You Don't Know: Unanswerable Questions for {SQuAD}},
  author={Rajpurkar, Pranav and Jia, Robin and Liang, Percy},
  booktitle={Proceedings of the 56th Annual Meeting of the Association for Computational Linguistics (ACL)},
  pages={784--789},
  year={2018}
}

@inproceedings{clark2020electra,
  title={{ELECTRA}: Pre-training Text Encoders as Discriminators Rather Than Generators},
  author={Clark, Kevin and Luong, Minh-Thang and Le, Quoc V. and Manning, Christopher D.},
  booktitle={International Conference on Learning Representations (ICLR)},
  year={2020}
}

@inproceedings{warner2025modernbert,
  title={Smarter, Better, Faster, Longer: A Modern Bidirectional Encoder for Fast, Memory Efficient, and Long Context Finetuning and Inference},
  author={Warner, Benjamin and Chaffin, Antoine and Clavi{\'e}, Benjamin and Weller, Orion and Hallstr{\"o}m, Oskar and Taghadouini, Said and Gallagher, Alexis and Raja, Raja and Ladhak, Faisal and Aarsen, Tom and Cooper, Nathan and Adams, Griffin and Howard, Jeremy and Poli, Iacopo},
  booktitle={Proceedings of the 63rd Annual Meeting of the Association for Computational Linguistics (ACL)},
  year={2025}
}

@inproceedings{he2021deberta,
  title={{DeBERTa}: Decoding-enhanced {BERT} with Disentangled Attention},
  author={He, Pengcheng and Liu, Xiaodong and Gao, Jianfeng and Chen, Weizhu},
  booktitle={International Conference on Learning Representations (ICLR)},
  year={2021}
}

@inproceedings{guo2017calibration,
  title={On Calibration of Modern Neural Networks},
  author={Guo, Chuan and Pleiss, Geoff and Sun, Yu and Weinberger, Kilian Q.},
  booktitle={International Conference on Machine Learning (ICML)},
  pages={1321--1330},
  year={2017}
}

@inproceedings{geifman2017selective,
  title={Selective Classification for Deep Neural Networks},
  author={Geifman, Yonatan and El-Yaniv, Ran},
  booktitle={Advances in Neural Information Processing Systems (NeurIPS)},
  volume={30},
  year={2017}
}

@article{brier1950verification,
  title={Verification of Forecasts Expressed in Terms of Probability},
  author={Brier, Glenn W.},
  journal={Monthly Weather Review},
  volume={78},
  number={1},
  pages={1--3},
  year={1950}
}

@article{koenker1978regression,
  title={Regression Quantiles},
  author={Koenker, Roger and Bassett, Gilbert},
  journal={Econometrica},
  volume={46},
  number={1},
  pages={33--50},
  year={1978}
}

@inproceedings{romano2019conformalized,
  title={Conformalized Quantile Regression},
  author={Romano, Yaniv and Patterson, Evan and Cand{\`e}s, Emmanuel J.},
  booktitle={Advances in Neural Information Processing Systems (NeurIPS)},
  volume={32},
  year={2019}
}

@article{su2024roformer,
  title={{RoFormer}: Enhanced Transformer with Rotary Position Embedding},
  author={Su, Jianlin and Ahmed, Murtadha and Lu, Yu and Pan, Shengfeng and Bo, Wen and Liu, Yunfeng},
  journal={Neurocomputing},
  volume={568},
  pages={127063},
  year={2024}
}

@inproceedings{izmailov2018averaging,
  title={Averaging Weights Leads to Wider Optima and Better Generalization},
  author={Izmailov, Pavel and Podoprikhin, Dmitrii and Garipov, Timur and Vetrov, Dmitry and Wilson, Andrew Gordon},
  booktitle={Conference on Uncertainty in Artificial Intelligence (UAI)},
  pages={876--885},
  year={2018}
}

@inproceedings{haas2017bringing,
  title={Bringing the Web up to Speed with {WebAssembly}},
  author={Haas, Andreas and Rossberg, Andreas and Schuff, Derek L. and Titzer, Ben L. and Holman, Michael and Gohman, Dan and Wagner, Luke and Zakai, Alon and Bastien, JF},
  booktitle={Proceedings of the 38th ACM SIGPLAN Conference on Programming Language Design and Implementation (PLDI)},
  pages={185--200},
  year={2017}
}

@inproceedings{greshake2023not,
  title={Not What You've Signed Up For: Compromising Real-World {LLM}-Integrated Applications with Indirect Prompt Injection},
  author={Greshake, Kai and Abdelnabi, Sahar and Mishra, Shailesh and Endres, Christoph and Holz, Thorsten and Fritz, Mario},
  booktitle={Proceedings of the 16th ACM Workshop on Artificial Intelligence and Security (AISec)},
  pages={79--90},
  year={2023}
}

@inproceedings{vinyals2015pointer,
  title={Pointer Networks},
  author={Vinyals, Oriol and Fortunato, Meire and Jaitly, Navdeep},
  booktitle={Advances in Neural Information Processing Systems (NeurIPS)},
  volume={28},
  year={2015}
}

@inproceedings{reimers2019sentence,
  title={Sentence-{BERT}: Sentence Embeddings using Siamese {BERT}-Networks},
  author={Reimers, Nils and Gurevych, Iryna},
  booktitle={Proceedings of the 2019 Conference on Empirical Methods in Natural Language Processing (EMNLP)},
  pages={3982--3992},
  year={2019}
}

@article{willard2023efficient,
  title={Efficient Guided Generation for Large Language Models},
  author={Willard, Brandon T. and Louf, R{\'e}mi},
  journal={arXiv preprint arXiv:2307.09702},
  year={2023}
}

\end{document}